\documentclass{openxnav}
\microtypesetup{expansion=false}
\usepackage{amsmath}
\newcommand*{\paperdate}{2026.12.23}
\newcommand*{\contactemail}{\href{mailto:hanzheng@sjtu.edu.cn}{hanzheng@sjtu.edu.cn}, \href{mailto:qintong@sjtu.edu.cn}{qintong@sjtu.edu.cn}}
\newcommand*{\projectlink}{\url{https://zyt-aim.github.io/OpenXNav}}
\newcommand*{\codelink}{\url{https://github.com/ZYT-AIM/OpenXNav}}

\newcommand{\heading}[1]{\section{#1}}
\newcommand{\subhead}[1]{\subsection{#1}}
\newcommand{\plate}[4]{\par\noindent\begin{minipage}{\linewidth}
\centering\includegraphics[width=#1\linewidth]{#2}
\captionof{figure}{#4}\label{fig:#3}\end{minipage}\par\vspace{0.6\baselineskip}}
\title{OpenXNav: A Generalist Physical Agent\\for Any Open-World Navigation}
\author[1]{Han Zheng}
\author[1]{Zhe Chen}
\author[1]{Yijian Li}
\author[2,*]{Guli Zhang}
\author[2]{Kaixuan Wang}
\author[2]{Xiaozhi Chen}
\author[2]{\protect\newline Shaojie~Shen}
\author[1]{Ming~Yang}
\author[1,\dagger]{Tong Qin}
\renewcommand{\affiliationlist}{\affiliationformat[1]{Shanghai Jiao Tong University}, \affiliationformat[2]{Zhuoyu Technology}}
\contribution[*]{Project leader}
\contribution[\dagger]{Corresponding author}
\newcommand{\field}[2]{\metadataformat[#1]{\vphantom{gy}\ifx#2\empty\textcolor{metalinkgray!25}{\rule{94pt}{0.3pt}}\else#2\fi}\par}
\renewcommand{\metadatalist}{\field{Date}{\paperdate}\field{Correspondence}{\contactemail}\field{Project page}{\projectlink}\field{Code}{\codelink}}
\abstract{How much navigational intelligence must we build into a robot, and how much do foundation models already possess? We introduce \textbf{OpenXNav}, a generalist physical agent for open-world navigation across any environments and any tasks. Without predefined task categories or explicit subtask decomposition, the model decides what information to seek and where to move. It uses a history of panoramic views and robot poses as context, queries digital maps and guides motion through pixel goals. Across 16 field trials totalling 5.270~km, the robot navigated at night using daytime photographs, independently found and read a site map to locate multiple buildings, negotiated stairs, escalators, lifts and footbridges, navigated metro stations, boarded a bus and completed a 1.723-km indoor--outdoor meal delivery. Foundation models already exhibit strong semantic generalization. Overengineering agent harnesses or skills constrains the model’s inherent intelligence. \textbf{Appropriate context, digital tools and physical interfaces unlock this intelligence for various open-world navigation.}
}
\hypersetup{pdftitle={OpenXNav: A Generalist Physical Agent for Any Open-World Navigation},pdfauthor={Han Zheng, Zhe Chen, Yijian Li, Guli Zhang, Kaixuan Wang, Xiaozhi Chen, Shaojie Shen, Ming Yang, Tong Qin}}
\begin{document}
\maketitle
\setstretch{1.08}
\begingroup
\setlength{\parskip}{9pt plus 1pt}
\section{Introduction}
A navigation app may announce “You have arrived” while we are still standing outside a shopping centre, several floors away from the caf\'e we are trying to find. Once inside, we might walk past an escalator to read a directory across the hall, only to discover that the caf\'e is upstairs and return to the very escalator we just passed. We can embark on such a journey without knowing which sources of information will be available, which questions we will need to ask or even which places we will need to visit along the way.

Embodied navigation research has traditionally studied these abilities through distinct tasks. An agent may be asked to reach a specified position (PointNav)~\cite{point}, find an object of a given category (ObjectNav)~\cite{object} or follow verbal directions through a visual environment (VLN)~\cite{vln}. Recent efforts towards generalist navigation have sought to unify these abilities by training individual models across multiple tasks~\cite{navfom,holo} or equipping reasoning models with repertoires of skills that they can select and extend~\cite{saycan,asena}. Qwen-RobotNav switches between task modes and adjusts how it processes visual history~\cite{qwenrobotnav}. ABot-N1 uses image-space anchor points to guide motion across tasks~\cite{abotn1}.

Yet in the open world, the problems a robot must solve can themselves emerge during a journey. A floor plan, for example, can be supplied as an input to a navigation task. Given only the name of a shop, finding that very floor plan may itself become a navigation goal.

\newpage
The emergence of foundation models invites us to reconsider how much navigational intelligence must be explicitly engineered. A single model can interpret natural language, recognise unfamiliar landmarks, read maps and reason about spatial relationships. A model capable of reading a directory may also be capable of deciding when to look for one. How these abilities manifest in a physical agent depends partly on the software surrounding the model, often referred to as the agent harness. The harness determines what the model can observe, how it accesses past experience and which actions it can express.

To return to the escalator after reading the directory, a robot may need to recall where it saw the escalator and which turns it took afterwards. The agent harness determines which of these observations the model can retrieve. NavGPT-3, for instance, gives reasoning, action and monitoring threads separate contexts and controls which thread can direct the robot~\cite{navgpt3}. Mobility VLA organises a recorded tour around a topological graph~\cite{mobility}, whereas NavMCP maintains evidence from successive object searches~\cite{navmcp}.

Such structures facilitate retrieval, but their design inevitably reflects assumptions about what information will matter later. A description of a shopfront may preserve its name while overlooking a sign pointing towards a lift that becomes important on the return journey. As foundation models become more capable, can the cognitive architectures built around them become simpler? We hypothesised that the diversity of navigation behaviours need not be matched by an equally diverse set of engineered cognitive mechanisms. Realising this possibility in the physical world presents three challenges.

First, a foundation model requires sufficient context to interpret its surroundings in light of past experience, including observations whose relevance emerges only later.

Second, it must be able to interact with both the digital and physical worlds. Searching across floors~\cite{travexplorer}, following online directions~\cite{waytrace} and navigating between indoor and outdoor environments~\cite{xnav} can all arise within a single journey. Locating a shop may involve querying a digital map, physically approaching a directory or combining information from both. Choosing how to acquire information is itself part of navigation.

{\rightskip=0pt plus 1.2em \parfillskip=0pt plus 0.65\linewidth Third, intelligent behaviour must be sustained across two timescales. Over seconds, the robot and its surroundings continue to change while the model reasons~\cite{dual,zero}. VbotNav-0 addresses this delay by allowing an onboard policy to generate local trajectories between updates from a cloud policy~\cite{vbotnav}. Over minutes or hours, accumulated experience increases computational demands and eventually exceeds the model’s context capacity.\par}

Here we introduce OpenXNav, a framework that transforms a foundation model into a generalist physical agent for open-world navigation (Fig.~\ref{fig:architecture}). Our design follows a simple principle. We define how the model can perceive and interact with the world, leaving it to determine how to fulfil each request. OpenXNav operates without predefined navigation task categories or explicit subtask decomposition.

A multimodal context provides a chronological record of panoramic observations, robot poses and interactions (Fig.~\ref{fig:architecture}A). A shared set of digital and physical tools enables the model to search for places, request directions and direct robot motion. To move, the model points to a pixel on visible ground~\cite{goalpixel,supernav}. A local planner uses depth and the camera pose at image capture to anchor the selected point in three dimensions and plan a trajectory towards it (Fig.~\ref{fig:architecture}B). An asynchronous runtime allows motion to continue during reasoning and compresses accumulated experience in the background (Fig.~\ref{fig:architecture}C).

Approaching a destination, moving closer to read a directory and returning to a previously observed crossing all share the same physical action interface. We specify how a point in an image becomes a physical goal. The foundation model determines what that goal is for.

\plate{1}{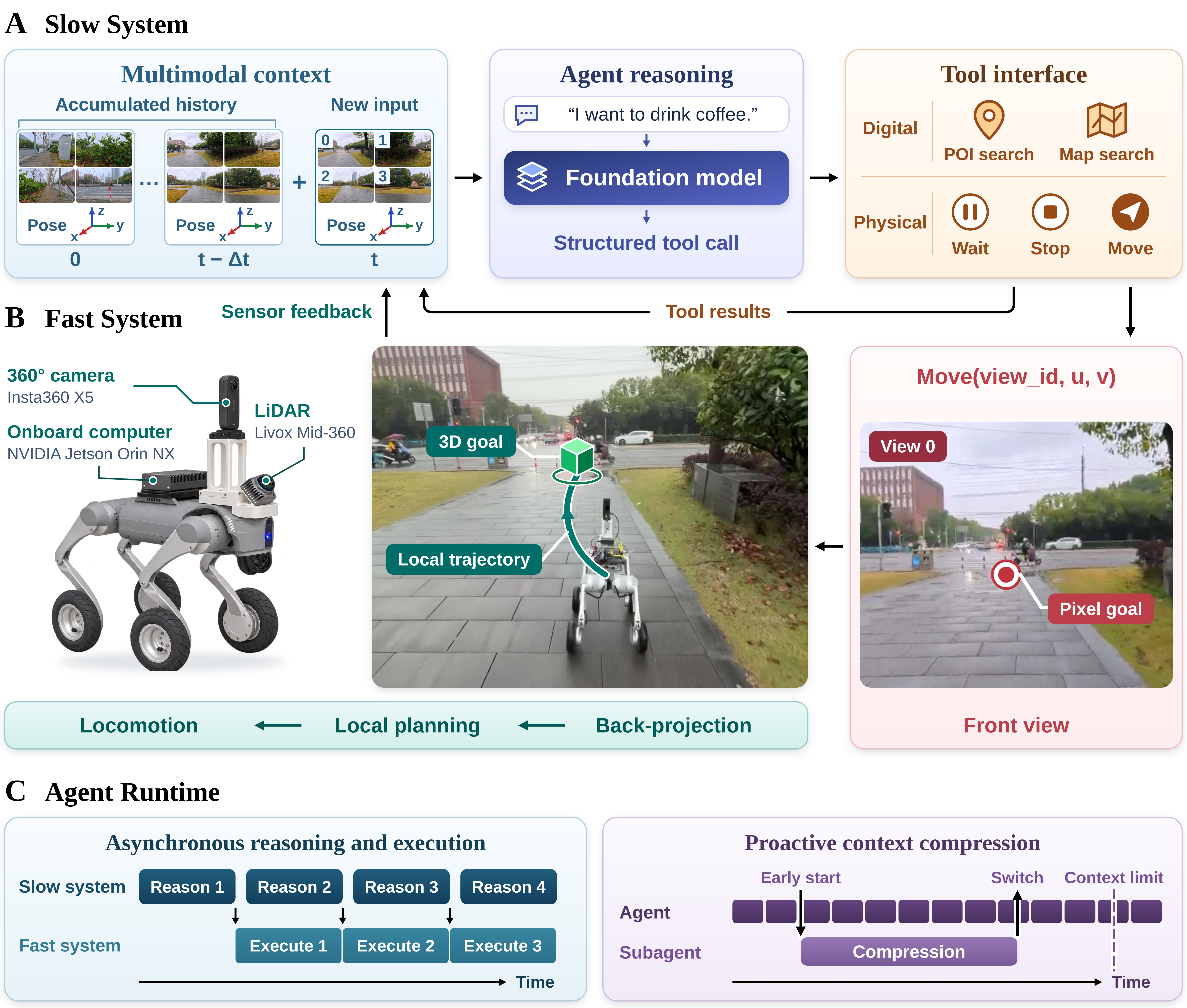}{architecture}{\textbf{OpenXNav architecture for open-world navigation.}
\textbf{A,} The foundation model uses multimodal context to select a digital or physical tool.
\textbf{B,} The fast system converts the selected pixel (red circle) into a fixed 3D goal (green cube) and plans a local trajectory.
\textbf{C,} The robot moves during reasoning (left), and the model continues making decisions during context compression (right). The selected pixel comes from a recorded run. The coffee request and \mbox{3D overlays are illustrative.}}

Across 16 field trials covering 5.270~km, the same architecture supported journeys ranging from boarding a bus to completing a 1.723-km meal delivery across city streets and multistorey buildings (Figs.~\ref{fig:examples} and~\ref{fig:delivery}). In 38 paired simulations of sequential object search, retaining earlier images increased the proportion of episodes in which the agent reached all five targets in order from 73.7\% to 89.5\%, even when textual history, poses and action feedback were available in both conditions (Fig.~\ref{fig:tests}). These results suggest that past observations can preserve information whose value becomes apparent only as a journey unfolds.

In one field trial, the robot used a site map supplied by the user to locate a building. In another, given only the numbers of three buildings, it independently approached a directory, positioned itself to read the map and used it to locate all three. The user had specified three destinations. The robot chose a fourth to \mbox{learn how to reach them.}

\par\endgroup
\clearpage
\plate{1}{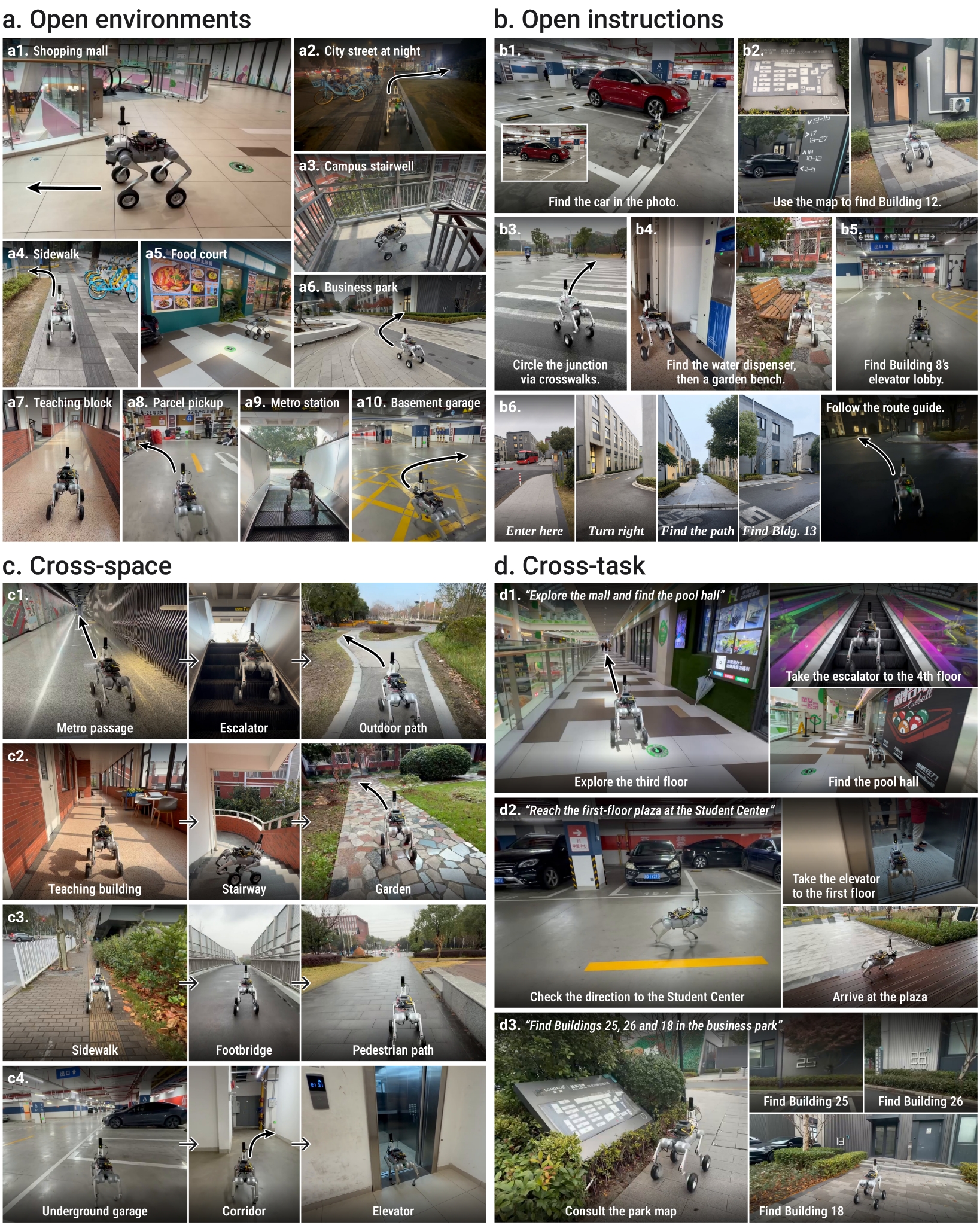}{examples}{\textbf{A single architecture for navigation across environments and tasks.}
\textbf{a,} OpenXNav navigates ten indoor and outdoor environments without site-specific adaptation.
\textbf{b,} Users can describe a destination in natural language, photographs or maps.
\textbf{c,} A single request can take the robot across streets, buildings and underground spaces.
\textbf{d,} The robot determines what information to seek, which places to explore and how to reach its destination as the journey unfolds.}
\clearpage
\heading{Results}
\subhead{Autonomous navigation across diverse real-world environments}
Everyday journeys often take us through diverse physical environments, from building interiors and underground passages to city streets and open campuses. A single journey may span several of these environments, each offering only part of the information needed to reach a destination. The signs that guide a traveller out of a metro station, for example, may be of little use on the street above. We first investigated whether OpenXNav could follow a single instruction as both its surroundings and the \mbox{available sources of guidance changed.}

We deployed OpenXNav in ten real-world settings that varied considerably in spatial scale, layout and visual appearance (Fig.~\ref{fig:examples}a). These included structurally repetitive underground car parks, multistorey shopping centres, university buildings, business parks and city streets after dark. We used the same navigation architecture throughout, without additional training or site-specific tuning.

Across 16 field trials, the robot travelled 5.270~km. OpenXNav retained control of the robot’s motion throughout all 16 trials without human takeover. As the quadruped lacked a robotic arm, three trials involved human assistance with physical interactions, including operating lift controls, providing access through a gate and placing a meal in the robot’s basket.

The sources of guidance available to the robot changed even within individual journeys (Fig.~\ref{fig:examples}c). In one trial, the robot was asked to leave a metro station through exit~7 and continue towards the east gate of Shanghai Jiao Tong University. Underground, OpenXNav interpreted overhead signs to identify the appropriate passage and locate an escalator. Exit~7 was the destination indicated by the station signs and an intermediate goal in the user’s request. At street level, the robot continued along outdoor pedestrian paths towards the campus, completing the 657-m journey without further navigational instructions (Fig.~\ref{fig:examples}c1). We observed the same ability to navigate continuously across spaces on journeys from a teaching building down a stairway into a garden and across a footbridge linking two pedestrian paths (Fig.~\ref{fig:examples}c2,c3).

In the metro trial, the user had explicitly specified which exit to take. Could OpenXNav determine how to move between environments when the user specified only the destination? In another trial, the robot started in an underground car park with the request “Reach the first-floor plaza at the Student Center” (Fig.~\ref{fig:examples}d2). The destination was neither visible nor on the same floor. Using the sparse directional signs available underground, OpenXNav identified a route towards the building, located a lift and travelled to the first floor before continuing outdoors to the plaza. The user had specified where the journey should end, leaving the robot to determine how the spaces along the way were connected.

\subhead{Autonomous navigation guided by human intent}
People can often articulate their navigation needs without knowing in advance which tasks are required to fulfil them. We therefore investigated how OpenXNav interpreted requests expressed in different forms and determined which intermediate objectives to pursue as it acquired information about its surroundings.

Users could specify destinations, route constraints, sequences of visits and completion criteria through natural language, reference images or a combination of both (Fig.~\ref{fig:examples}b). Even the role of a photograph depended on the accompanying request. In an underground car park, a single photograph enabled the robot to identify a vehicle without a parking bay number (Fig.~\ref{fig:examples}b1). In another trial, four photographs taken in daylight conveyed an entire route that the robot followed after dark (Fig.~\ref{fig:examples}b6). Despite the change in illumination, OpenXNav matched the entrance, a right turn and an alley to their daytime appearances before recognising the building shown in the final photograph.

\begin{samepage}
Users could also specify a journey without giving the robot a new destination. At a road junction, the robot was asked to complete exactly one circuit using the pedestrian crossings and return to its starting point (Fig.~\ref{fig:examples}b3). The distance to the requested endpoint was already zero when the trial began. OpenXNav followed the crossings and connecting pavements in sequence and stopped upon returning to the same corner. What distinguished successful completion from the initial state was the journey between the two visits.
\par\end{samepage}

In a business park, the user specified three destinations without providing a route to any of them. The entire request was “Find Buildings~25, 26 and 18 in the business park” (Fig.~\ref{fig:examples}d3). Upon encountering a directory set into a hedge, OpenXNav approached it and adjusted its position to obtain a readable view of the map. It used the relative locations of the buildings to plan its route and subsequently identified \mbox{each building by its number.}

In a separate trial, the user had supplied a site map and explicitly asked the robot to use it to find Building~12 (Fig.~\ref{fig:examples}b2). OpenXNav established its position by matching landmarks on the map to its surroundings. Both searches required the ability to interpret a map. The three-building search required an additional decision. Before the robot could read the information that would guide the rest of its journey, it had to decide whether the directory was worth approaching. The user had neither supplied a map nor asked the robot to \mbox{look for one.}

The same physical action could also serve different purposes depending on the user’s intent. When instructed to locate the exit of an underground car park and enter the adjacent lift, OpenXNav found the lift, waited for its doors to open and entered the cabin, completing the task (Fig.~\ref{fig:examples}c4). On the journey to the Student Center plaza, entering a lift was an intermediate objective that the robot had selected for itself (Fig.~\ref{fig:examples}d2).

The extent to which users prescribed the sequence of visits also varied. In a university building, the robot followed an explicit request to locate a water dispenser beside a third-floor classroom and then visit a bench in the first-floor garden (Fig.~\ref{fig:examples}b4). In a shopping centre, the request was simply “Explore the mall and find the pool hall” (Fig.~\ref{fig:examples}d1). OpenXNav searched the third-floor gallery, took an escalator to the fourth floor and identified the pool hall by its lettering and a pattern of billiard balls. The user had specified what would end the search. The robot decided when to leave one floor and where to continue looking.

What the user specified in one journey, OpenXNav could determine for itself in another. This extended to the sources of information to consult, the intermediate destinations to visit and the order in which to pursue them. The same architecture accommodated these different degrees of guidance without predefined task categories or explicit subtask decomposition.

\subhead{A 1.723-km autonomous delivery from a single instruction}
On both legs of our longest journey, the walking directions ended at street level. Both destinations were upstairs. The robot started in Building~17 in a business park near Shanghai Jiao Tong University (Fig.~\ref{fig:delivery}). In a single instruction, the user asked it to collect a meal from the second floor of Dining Hall~4 on campus, return to its starting building and take the lift to the third floor for delivery. The user supplied no route between the two buildings.

OpenXNav located the building exit, identified the dining hall through a point-of-interest search and queried a mapping service to obtain a 719-m walking route (Fig.~\ref{fig:delivery}, point~1). It followed the route out of the business park and along the city streets, waiting for a green light before crossing the junction (point~2).

When the dining hall came into view, the robot turned away from it. The entrance was visible across the road, but there was no pedestrian crossing where the robot stood (point~3). OpenXNav retraced its path to a marked crossing it had passed earlier, crossed the road there and approached the entrance along the opposite pavement. Reaching the crossing required the robot to move temporarily farther from its visible destination.

\plate{1}{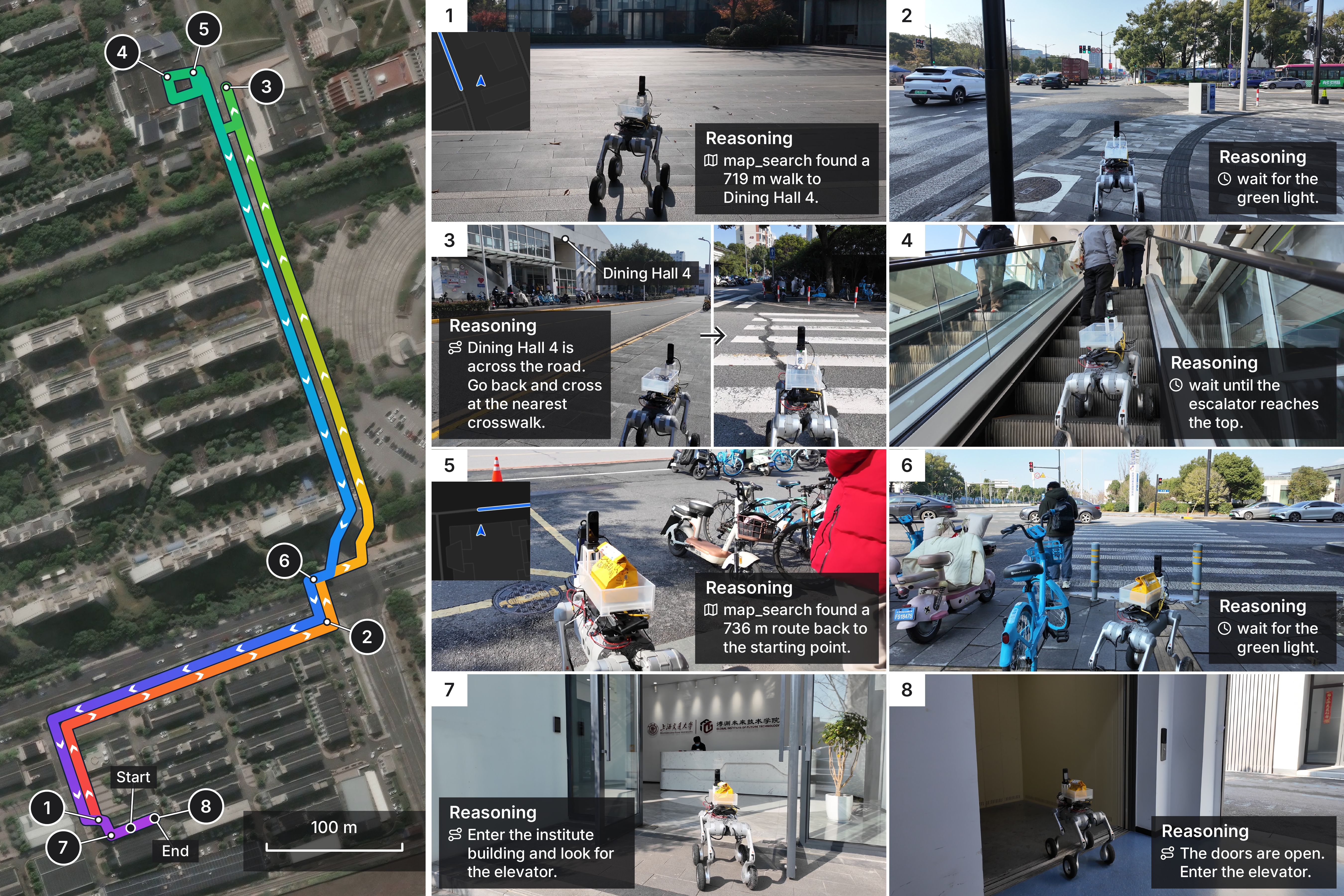}{delivery}{\textbf{Long-range indoor{\rmfamily\mdseries\textendash}outdoor meal delivery guided by a single instruction.} Left, The 1.723-km round trip between a business park and a university campus. Right, Eight stages of the journey. \textbf{1,2}, Route planning and a signal-controlled crossing. \textbf{3}, With the dining hall in sight, the robot retraced its path to a pedestrian crossing. \textbf{4}, The robot rode an escalator to the second floor to collect the meal. \textbf{5,6}, Return route planning and the second crossing. \textbf{7,8}, The robot entered Building~17, located the lift and entered it to reach the third floor. Text overlays \mbox{summarise selected navigation decisions.}}

Inside the dining hall, OpenXNav located an escalator leading to the second floor (point~4) and waited at the collection point while a person placed the meal in its basket. It then descended by escalator and obtained a 736-m walking route back to Building~17 (point~5).

The robot navigated back through the campus, crossed the junction (point~6) and returned to the building entrance. By then, the robot had completed both routes supplied by the mapping service. It had yet to fulfil the user’s original request. Without further instructions, OpenXNav entered the building (point~7), located the lift and took it (point~8) to the third floor to complete the delivery. The entire journey covered 1.723~km under a single initial instruction. Human assistance was limited to providing access through a gate and placing the meal in the robot’s basket.

The robot revisited two locations during the delivery. The return to Building~17 was specified in the original instruction. When the robot found no pedestrian crossing opposite the dining hall, it drew on its memory of the route to return to a crossing it had passed earlier. The current observation revealed the need for a detour, while an earlier observation provided the information needed to determine where to go. This behaviour illustrates how OpenXNav could draw on accumulated experience to resolve navigation problems that arose during a journey, without having to anticipate which observations would be relevant when they were first acquired.

\clearpage
\begingroup
\setstretch{1.18}
\setlength{\parskip}{11pt}
\subhead{How context, action interfaces and timing shape navigational intelligence}

\subsubsection*{Multimodal context for autonomous exploration}
The delivery trial raises a fundamental question about memory in navigation. How can a robot decide what to remember before it knows what it will need? The significance of the pedestrian crossing became apparent only after the robot had passed it. We used sequential object search in Habitat-GS~\cite{habgs} to investigate which components of the interaction history should remain available to the foundation model and whether sustained exploration requires additional search skills or explicitly structured memory.

In one apartment, OpenXNav located the first two targets, a refrigerator and a bathtub, with either its full interaction history or a sliding window containing the five most recent interactions (Fig.~\ref{fig:tests}a). The two trajectories then diverged. With the sliding window, the agent repeatedly returned to the kitchen and bathroom, travelling 204.4~m in 10~min without reaching a third target. With the full history, it followed the central corridor into the remaining rooms, located the flowers, laptop and air conditioner and completed the search in 69.0~m and 4~min~12~s.

Describing a scene in words or encoding it in a structured memory requires choosing which details to keep before their relevance is clear. Retaining the original image lets the model revisit details that the description or encoding may have omitted. Across 38 paired episodes, fifth-target arrival rates and success weighted by path length (SPL) were significantly higher with the full history than with either a sliding window or a history stripped of earlier images (Fig.~\ref{fig:tests}b).

Each image records what the robot saw. The corresponding pose records where the robot was and which way it faced. Together, they turn visual history into spatial memory, allowing the foundation model to infer spatial relationships across observations without building an explicit topological map. Removing explicit positions and headings from the model’s input had a relatively small effect, yielding 86.8\% fifth-target arrival and 54.1\% SPL. We attribute this modest difference primarily to the relatively small scale of the simulated environments and their distinctive semantic features. A refrigerator and a bathtub, for example, readily distinguish two rooms in an apartment. Spatial information is particularly important in large environments with repetitive visual structures, such as the shopping centres and underground car parks explored in our field trials, where distant corridors or parking aisles can appear almost identical.

How much additional structure does a foundation model need to organise its search? Recent navigation agents incorporate dedicated search and verification skills, as in SuperNav~\cite{supernav}, or structured spatial memory linked to a map constructed by simultaneous localisation and mapping, as in SuperNav-1.5~\cite{spatial}. OpenXNav adds each new observation to the multimodal context. Through its native attention mechanism, the foundation model can relate the current view to earlier views, poses and actions. It can use these relationships to direct exploration towards areas it has yet to search.

Across 150 episodes containing two to five targets, OpenXNav reached the first target in 97.3\% of episodes. From the second to the fifth target, ordered arrival rates remained between 89.3\% and 92.0\% among episodes containing the corresponding number of targets (Fig.~\ref{fig:tests}c). Published fifth-target arrival rates for SuperNav and SuperNav-1.5 were 39.5\% and 60.5\%, respectively~\cite{spatial}, compared with 89.5\% for OpenXNav. The agent visited every requested object and stopped in 133 of the 150 episodes. These findings suggest that overengineering memory harnesses or skills can limit a foundation model’s native ability to use context.

\newpage
\setstretch{1.11}
\setlength{\parskip}{4.5pt}
\subsubsection*{Grounding physical action in visual observations}
A vision--language model that recognises the entrance to a corridor can also indicate a patch of floor just inside it. We exploited this two-dimensional grounding ability to direct physical movement. The model selects a point on visually traversable ground, and the controller uses depth and the camera pose at image capture to recover its location in three dimensions (Fig.~\ref{fig:tests}d). The local planner then \mbox{determines how to reach it.}

We evaluated three action representations on the 100 instruction-following routes of OpenNav-100~\cite{opennav} (Fig.~\ref{fig:tests}e). The model often lacked the geometric precision needed to estimate distances to nearby obstacles. With discrete actions, these errors frequently led to repeated collisions and stalled progress. Executing successive sequences of discrete steps and turns also interrupted the continuity of motion. With bird’s-eye-view (BEV) goals, the model predicted target coordinates \((x,y)\) in an egocentric reference frame. Even when the predicted direction was appropriate, inaccurate distance estimates could place the goal \mbox{outside the traversable area.}

Pixel goals allowed the model to exploit its visual grounding ability to identify suitable regions directly in the image, while depth measurements supplied the metric information required for motion planning. Pixel goals achieved 91\% success and 77.69\% SPL, compared with 77\% and 67.40\% for BEV goals and 59\% and 53.23\% for discrete actions.

We also examined whether a foundation model could improve the performance of an existing navigation policy through explicit subtask decomposition. In a three-level architecture, a reasoning model (System 2) assigns verbal subtasks to a navigation policy (System 1), which directs a motion controller (System 0). We connected OpenXNav to LightNav-0~\cite{light} without joint training (Fig.~\ref{fig:tests}f). LightNav-0 achieved 59\% success and 55.72\% SPL with the original instructions, compared with 57\% and 50.18\% when following \mbox{verbal subtasks generated by OpenXNav.}

A verbal interface can require two models to solve the same grounding problem. Once the reasoning model has identified a doorway, instructing the navigation policy to go through it requires the policy to identify the same doorway and determine when the subtask is complete. The policy must also generalise to instructions generated by another model, potentially outside its training distribution. For a moving robot, the meaning of an instruction can change even during inference. By the time the robot receives the instruction “turn at the next doorway”, it may already have passed the intended doorway.

\subsubsection*{Continuous navigation across two timescales}
A pixel coordinate is likewise specific to a particular observation. The physical location it identifies, however, remains fixed as the robot moves. Back-projecting the pixel using the camera pose at image capture preserves the intended location even when the robot has moved or turned during inference. The controller can therefore plan from the robot’s current position towards a goal selected from an earlier view. This allows the robot to continue towards one goal while the foundation model selects the next (Fig.~\ref{fig:tests}g).

We compared serial and asynchronous execution on the same 100 routes, keeping the model, interaction history and motion controller fixed. Under serial execution, movement alternated with pauses as the controller awaited the next decision (Fig.~\ref{fig:tests}h). These pauses occurred on all 100 routes under serial execution. With asynchronous execution, only three routes involved brief waits for a decision. Median cumulative waiting time fell from 5.92~s per route to zero. Mean journey time decreased from 42.88 to 32.27~s, a saving of 10.61~s.

Over longer journeys, the very observations that helped the agent explore became increasingly costly to process. In long-horizon experiments, we tracked input length and decision latency over 350 consecutive decisions per run (Fig.~\ref{fig:tests}i). With the full history, the input grew from 1,087 to 185,167 tokens, and mean decision latency rose from 1.74~s in the first 25 decisions to 6.01~s in the last 25.

\par\endgroup
\setstretch{1}
\begingroup
\captionsetup[figure]{name=Fig.}
\plate{1}{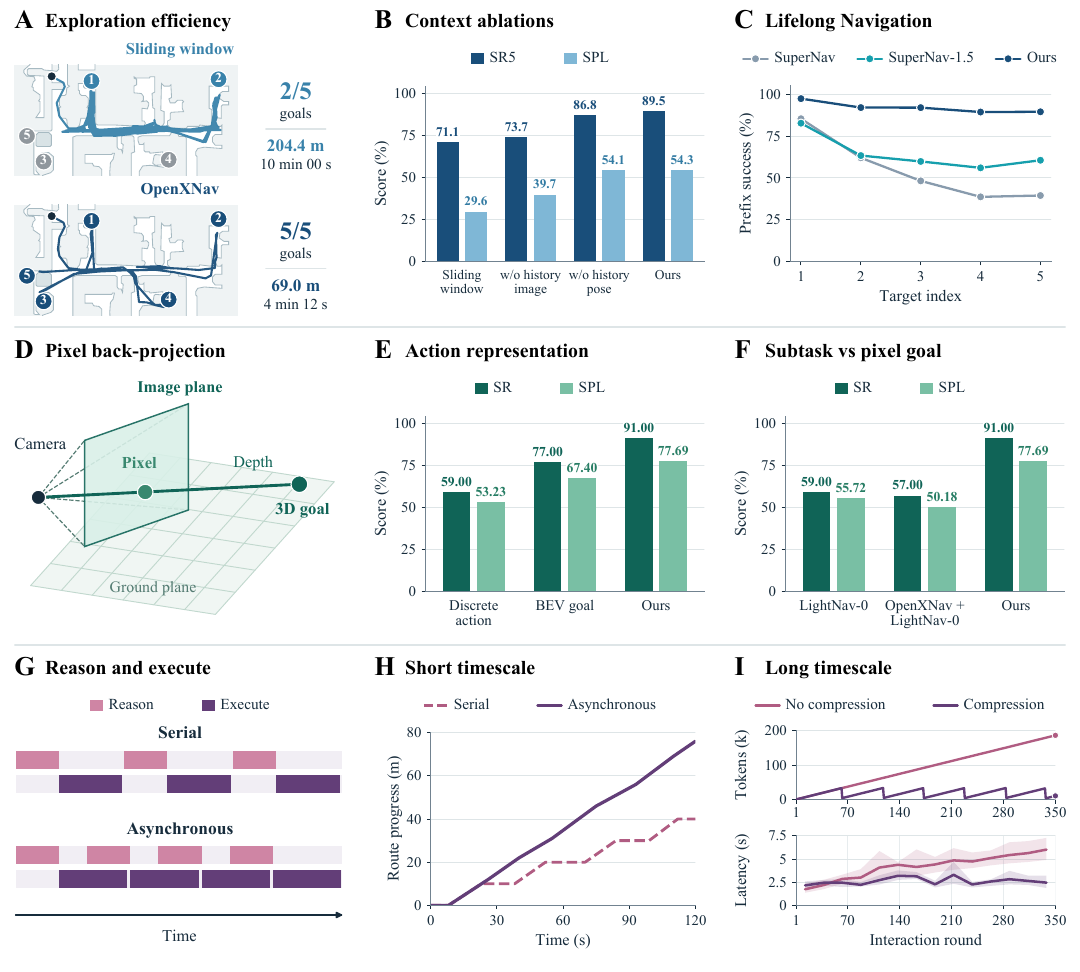}{tests}{\textbf{\textbar{} How context, action representation and timing shape navigation.}
\textbf{A}, Exploration trajectories with a sliding window (top) and full history (bottom) in Habitat-GS episode 181, shown until stopping or 10~min. Dots mark starting positions, numbers indicate target order and grey labels denote unreached targets.
\textbf{B}, Context ablations across 38 five-target episodes. SR$_{5}$ denotes ordered arrival at all five targets and SPL denotes success weighted by path length. The pose ablation removes both current and historical poses.
\textbf{C}, Successive target arrival rates ($n=150$, 150, 112, 75 and 38, respectively). SuperNav and SuperNav-1.5 results are from Guo et al.~\cite{spatial}.
\textbf{B,C}, Each episode has a 3,600-s budget.
\textbf{D}, Back-projection of a pixel into a fixed three-dimensional goal.
\textbf{E,F}, Success rate (SR) and SPL on 100 OpenNav-100 routes across action representations (\textbf{E}) and navigation architectures using verbal subtasks or pixel goals (\textbf{F}).
\textbf{G,H}, Serial and asynchronous execution (\textbf{G}) and corresponding route progress (\textbf{H}). Plateaux indicate waiting.
\textbf{I}, Input length and decision latency over 350 interactions with and without background compression. Latency curves show means over 25 consecutive decisions. Shading indicates the 10th--90th percentiles.}
\endgroup

\enlargethispage{0.6\baselineskip}
To prevent the growing interaction history from exhausting the context window, mitigate the risk of hallucinations and limit increases in inference latency, OpenXNav proactively initiated background compression. The agent continued to navigate while earlier interactions were summarised, switching to a shorter history six times. Input length peaked at 33,924 tokens, and mean decision latency remained between 2.16 and 3.30~s across successive blocks of 25 decisions. Successive compression cycles allowed the agent to accumulate new experience while limiting the amount of history processed at each decision. At the shorter timescale, the robot continued to move while the model reasoned. At the longer timescale, the model continued to reason while its accumulated experience was being condensed.

\clearpage
\setstretch{1.035}
\heading{Discussion}
A robot may return to a kitchen to find an object it noticed while looking for something else. During the delivery, OpenXNav returned to a pedestrian crossing to reach the dining hall. At the junction, returning to the starting point after one circuit was the task itself. A rule that discouraged revisiting places would miss these distinctions. Whether going back constitutes progress depends on the user’s intent and \mbox{the journey so far.}

How much of this judgement must we build into a robot? Our findings suggest that contemporary foundation models already possess much of the semantic understanding required for open-world navigation. OpenXNav draws on this capacity through multimodal context, digital tools and a common interface for physical action. Associating panoramic observations with robot poses turns a sequence of images into a spatial memory. Removing earlier images while retaining the latest views, text, poses and action feedback reduced fifth-target arrival from 89.5\% to 73.7\%. A description of a shopfront may omit a sign pointing back to a lift. Retaining the image allows the agent to ask a different question of the same observation later.

The model can also decide when and how to acquire new information as a journey unfolds~\cite{goat,navverse}. During the delivery, OpenXNav queried a digital map for walking directions. In the business park, it approached a directory to locate three buildings. In one case, a map guided movement. In the other, movement made the map available. An image also serves as a reference for physical action. Projecting a selected pixel into three dimensions preserves the intended location as the viewpoint changes. The robot can therefore move while the model reasons, and the model can continue reasoning while earlier experiences are condensed.

The diversity of behaviours exhibited by a physical agent need not be matched by a corresponding complexity in its cognitive architecture. In OpenXNav, the designer specifies how a point in an image becomes a physical goal. The foundation model decides what that point is for.

A limitation of OpenXNav is its inability to manipulate objects. The robot therefore required human assistance to operate lifts and collect meals. \textbf{Future work} could extend the physical interface to support manipulation, unifying navigation and object interaction~\cite{manip}.

\heading{Methods}

\subhead{Generalisation across environments and tasks}

We designed OpenXNav to generalise across two dimensions of navigation. A single request can take a robot through several physical environments, each with different spatial layouts, visual appearances and sources of guidance. Conversely, the same environment can support markedly different navigation tasks. A lift in a car park, for example, may serve as a landmark for locating a parking space, a destination in its own right or a means of reaching another floor.

To accommodate both forms of generalisation, we kept three components of the architecture independent of the environment and task (Fig.~\ref{fig:architecture}): a multimodal context representing the robot’s experience, digital tools for acquiring geographic information and a unified interface for physical action.

OpenXNav comprises a slow reasoning system and a fast motion system. The slow system uses a multimodal foundation model to interpret the user’s request, acquire information and determine where to move. The fast system converts the model’s spatial decisions into locally feasible trajectories and controls locomotion. The two systems operate asynchronously.

We supplied the user’s original request directly to the foundation model without assigning a predefined task category or imposing a sequence of navigation subtasks. The request could specify a destination, a route, an ordered set of visits or conditions for completion. The model retained access to the same tools throughout the journey and could determine which information to acquire and which intermediate objectives to pursue as its surroundings changed.

\subhead{Multimodal context}

The context supplied to the foundation model comprised the user’s request, the robot’s accumulated experience and its latest observation (Fig.~\ref{fig:architecture}a). The request consisted of natural language and, where applicable, reference images. We kept these references distinct from observations acquired by the robot during navigation.

\textbf{Panoramic observations.} We projected each panoramic image into four perspective views facing forwards, right, backwards and left, indexed from 0 to 3, respectively. Each view covered a horizontal field of view of $90^\circ$. Together, the four views provided visual coverage of the robot’s surroundings, including regions it had already passed, without requiring additional rotation.

\textbf{Spatial Memory.} We associated each panoramic observation with the robot’s position and heading at the time of image capture. Let $I_t^{(i)}$ denote the image from view $i$ at time $t$, $\mathbf{p}_t$ the robot’s position in a fixed local coordinate frame and $\theta_t$ its heading. The resulting observation was
\begin{equation}
O_t=\bigl(\{I_t^{(i)}\}_{i=0}^{3},\mathbf{p}_t,\theta_t\bigr).
\end{equation}

Positions were expressed in metres and headings in radians. Associating visual observations with their acquisition poses gives the model access to both the appearance of a place and its location relative to earlier observations. This provides a spatial memory without requiring a separate representation of \mbox{places or their connectivity.}

\textbf{Incremental input.} At decision $k$, we represented the task-dependent context as
\begin{equation}
C_k=[R,H_{<k},O_k],
\end{equation}
where $R$ denotes the original request and $H_{<k}$ contains the available history of observations, actions and tool results preceding the latest observation.

Each interaction extended the context with newly acquired information. Through its native attention mechanism, the foundation model could relate the incoming observations to earlier views, poses, actions and feedback. We imposed no task-specific rules for selecting landmarks, identifying places to revisit or determining which visual details would be relevant to subsequent decisions. A reference image, a past observation and a current view could all inform the model’s decision. Only a current view could be used to specify \mbox{a new movement goal.}

\subhead{Digital and physical interaction interfaces}

OpenXNav allows the foundation model to acquire information through both digital queries and physical movement. Looking up a building on a digital map and approaching a directory to read its contents serve a common purpose, although only the latter requires the robot to change its physical viewpoint. We exposed both forms of interaction through a common tool interface (Fig.~\ref{fig:architecture}a).

\textbf{Digital tools.} Point-of-interest search returned candidate destinations in response to a textual query. The model inferred from panoramic observations whether the robot was indoors or outdoors and decided whether to consult a digital map. Calling Map Search opened a top-down map showing the robot’s current location and a walking route to the selected destination.

The map showed which way to proceed along the route. GPS provided an approximate position, while panoramic views showed the robot’s immediate surroundings. The foundation model combined all three to decide when and where to turn and whether the robot had reached its destination.

\textbf{Physical actions.} The physical interface comprised three actions, Move, Wait and Stop. A movement command specified a point on visible, traversable ground in one of the current camera views. Wait suspended locomotion while keeping the request active, allowing the model to respond to subsequent changes in the environment. Stop terminated the navigation task.

We distinguished between the system accepting a movement command, the robot waiting temporarily en route and the user’s request being fulfilled. For example, the robot could wait for the lift doors to open while the request to enter the lift remained active. The same movement interface therefore supported navigation towards a destination, exploration and active information acquisition.

\textbf{Grounding pixel goals in physical space.} A movement command took the form
\begin{equation}
\operatorname{Move}(i,u,v),
\end{equation}
where $i$ identifies the selected camera view and $u,v\in[0,1]$ are normalised horizontal and vertical image coordinates measured from the top-left corner.

For an image of width $W$ and height $H$, the corresponding homogeneous pixel coordinates are
\begin{equation}
\mathbf{q}=\begin{bmatrix}(W-1)u\\(H-1)v\\1\end{bmatrix}.
\end{equation}

Let $K_i$ denote the intrinsic matrix of view $i$, and let $R_i(t)$ and $\mathbf{c}_i(t)$ denote its camera-to-odometry rotation and camera centre at capture time $t$. The selected pixel defines a ray in the local odometry frame,
\begin{equation}
\label{eq:ray}\mathbf{r}(\lambda)=\mathbf{c}_i(t)+\lambda R_i(t)K_i^{-1}\mathbf{q},\qquad \lambda>0.
\end{equation}

The fast system traced this ray through an occupancy map built from LiDAR measurements to determine the three-dimensional movement goal (Fig.~\ref{fig:architecture}b). This supplied the metric information required to locate the selected point without requiring the foundation model to estimate its distance. We passed the resulting goal to SCAN-Planner~\cite{scan}, which assessed local traversability and generated a collision-free trajectory towards it. The planner updated the trajectory as the robot moved and new geometric observations became available. A subsequent movement command could replace the active goal.

\subhead{Asynchronous navigation across two timescales}

A physical robot continues to acquire observations and change its position while the foundation model processes an earlier view. Over longer journeys, the accumulated observations also increase the computational cost of subsequent decisions. We addressed these two temporal constraints through asynchronous motion execution and proactive context compression (Fig.~\ref{fig:architecture}c).

\textbf{Asynchronous reasoning and execution.} Each model request was associated with its source observation through a unique request identifier. While a response was pending, the motion controller could continue towards \mbox{the previously selected goal.}

Suppose that the model received an observation captured at time $t$ and returned a movement command at time $t+\Delta t$. We used the camera pose at $t$ to determine the physical goal $\mathbf{g}_t$ through equation~\eqref{eq:ray}. The planner then generated a trajectory from the robot’s updated position $\mathbf{p}_{t+\Delta t}$ towards $\mathbf{g}_t$. The capture pose determines where the model intended the robot to go. The current pose determines where the robot must start moving towards that location. This distinction preserves the spatial meaning of a decision even when the robot translates or turns during inference.

If the controller reached its active goal before the next decision became available, it could wait at that location. Otherwise, reasoning and motion proceeded concurrently.

\textbf{Proactive context compression.} To accommodate journeys extending beyond a single context window, we initiated background compression when the estimated input length reached a configurable threshold below the model’s context limit.

\begin{samepage}
A background agent compacted a snapshot of the preceding interactions. Meanwhile, the foreground agent continued to receive observations and make navigation decisions.
\par\end{samepage}

\begin{samepage}
Let $H_{\leq k}$ denote the history available when compression begins and $H_{(k,j]}$ the interactions accumulated before the compacted history becomes available. At a subsequent model request, we constructed the updated history as
\begin{equation}
\widetilde{H}_j=S(H_{\leq k})\,\parallel\,H_{(k,j]},
\end{equation}
where $S$ denotes background compaction and $\parallel$ denotes chronological concatenation.
\end{samepage}

Only the portion included in the snapshot was replaced. Observations, actions and tool results acquired during compression remained available in their original form. The process could be repeated as the journey continued.~At the shorter timescale, motion proceeded independently of the completion of each reasoning request. At the longer timescale, navigation proceeded independently of the maintenance of \mbox{its accumulated context.}

\subhead{Robotic platform and implementation}

We deployed OpenXNav on a wheeled quadruped equipped with an Insta360 X5 panoramic camera, a Livox Mid-360 lidar and an NVIDIA Jetson Orin NX onboard computer (Fig.~\ref{fig:architecture}b). The GPS positioning error was approximately 5~m. The panoramic camera supplied visual observations for high-level reasoning. We used SCAN-Planner~\cite{scan} for local planning and Elevator-LIO~\cite{elevatorlio} for robust localisation indoors and outdoors, across floors and during lift rides. We synchronised visual and spatial observations by interpolating odometry estimates to the capture timestamp of each panoramic frame. All four perspective views shared the same capture time. We retained the camera calibration and corresponding capture pose for the geometric projection of movement commands.

The onboard computer coordinated sensor processing, foundation model requests, tool execution and local motion planning. Real-world experiments used GPT-6.1 Terra, GPT-6.2 sol and GPT-6.3 Astra through Codex with reasoning effort set to low, yielding typical inference latencies of 2--5~s. OpenXNav is also compatible with other frontier models and agent harnesses. The observation format, navigation tools and physical action interface remained unchanged across deployments. No additional training or site-specific tuning was required. We evaluated 16 real-world journeys. Travel distance and elapsed time were measured over the recorded portion of each journey, including \mbox{both indoor and outdoor travel.}
\par

\setstretch{1.05}
{\small\interlinepenalty=10000
\newcommand{\papertitle}[2]{{\hypersetup{urlcolor=black}\href{#1}{#2}}}
\newcommand{\preprint}[4]{\bibitem{#1} #2 \papertitle{https://arxiv.org/abs/#4}{#3}. Preprint~at~\href{https://arxiv.org/abs/#4}{\texttt{arXiv:#4}}}
\newcommand{\etal}{\textit{et al.}}

}
\end{document}